# Integrating Heterogeneous Wearable Datasets for Fall Detection: An Empirical Evaluation with Federated Mobile Crowd Learning

Pijush Kanti Dutta Pramanik
*Center for Precision Health*
*McWilliams School of Biomedical Informatics*
*The University of Texas Health Science Center at Houston*
Houston, TX, USA
0000-0001-9438-9309

Zhongming Zhao
*Center for Precision Health*
*McWilliams School of Biomedical Informatics*
*The University of Texas Health Science Center at Houston*
Houston, TX, USA
0000-0002-3477-0914

**Abstract**— Adults over 60 have the highest death rates from falls, and prompt caregiver alerts can shorten the time a person remains unattended. Training detectors on pooled acceleration recordings raises privacy concerns, because the recordings reveal how people move through the day. This study examines fall detection as a case of Federated Mobile Crowd Learning (FMCL), in which phones and wearables keep their recordings and share only model updates. We compared federated averaging, FedProx and SCAFFOLD with centralised training and four user-specific detectors on four open datasets, using leave-subjects-out evaluation and thresholds fixed on separate validation subjects. After 60 rounds, federated averaging came within 0.007 of centralised training in area under the ROC curve (AUROC), yet its false-positive burden at the fixed threshold remained higher on some datasets, and after 15 rounds it was up to twenty times higher. FedProx and SCAFFOLD did not remove this gap consistently, and adding clients from other datasets helped at one dataset and hurt at two. A supervised model trained on each user’s own falls matched or exceeded the federated model on the three FallAllD sets and trailed it on the other three. The falls were scripted and analysed retrospectively, so the results do not establish performance during continuous monitoring.

## I. INTRODUCTION

Falls are the second leading cause of unintentional injury death worldwide, and death rates are highest in adults over 60 [1]. Post-fall outcomes also depend on the time to assistance. A long lie, an unintended period on the floor after a fall, can have short-term and long-term physical and psychological effects [2]. A phone or wearable that recognises a fall and alerts a caregiver can shorten the time to assistance, so fall detection is both a monitoring task for home and community care and a signal-processing problem.

A detector needs recordings of falls and of ordinary movement from many people, and acceleration traces of daily life describe how a person moves through the day. Pooling data from several institutions or households into a single training set entails moving personal health data. Federated learning avoids this by training a shared model from updates computed where the data are held [3] [4] [5]. Mobile crowd computing treats the phones and wearables of many people as a shared computing resource [6] [7] [8]. We call the combination of the two, applied to health signals, Federated Mobile Crowd Learning (FMCL) [9].

We simulate the two loops of an FMCL deployment, on-device inference and federated learning, on four open datasets, UniMiB SHAR [10], UMAFall [11], FallAllD [12] and KFall [13]. Federated studies of fall detection and activity recognition propose new training or personalisation schemes [14] [15] [16]. We address three deployment-relevant questions: how the false-positive-window burden differs between federated and pooled training at a threshold fixed before testing, whether recordings made with different devices and placements can be combined, and how a federated model compares with detectors built from one user's own recordings. A missed fall leaves a person unattended, and false-positive windows could generate additional alerts for a caregiver, so the operating point matters alongside the ranking accuracy.

We compare plain federated averaging [4] with FedProx [17] and SCAFFOLD [18], two methods designed for heterogeneous clients, and with centralised training, training on other datasets alone and four user-specific detectors. Alongside the area under the ROC curve (AUROC), we report the false-positive windows per recorded hour at a validation-frozen threshold, the sensitivity that threshold reaches on test users, and the communication cost per participant. Each dataset and device set is characterised by client count, client-size skew, label balance and device-domain separability (Section V-C).

The datasets contain falls scripted by volunteers, mostly young adults, and the evaluation is a retrospective classification of trigger candidates. A fall trial contributes one window centred on its largest peak, which is known only after the trial, and an activity trial contributes every peak. Event matching, duplicate alarms, alarm latency and continuous operation are not modelled. A false-positive window is a scored activity window above the threshold; windows from one event are counted separately, so these counts are not rates of distinct alarms.

## II. FMCL: TWO LOOPS ON ONE DEVICE FLEET

An FMCL deployment [9] runs two loops on the same already-deployed devices. In the inference loop, a device monitors its own acceleration, and when the acceleration magnitude crosses a trigger threshold, it scores the surrounding 3-s window using the current model. In the learning loop, devices train on their own labelled data for a local epoch and send the updated model to an aggregator, which averages the updates and returns a new model. The model size sets the cost of each round of the learning loop, and the number of triggers sets how often the inference loop runs the model.

## III. RELATED WORK

Early wearable fall detectors applied thresholds to the resultant acceleration [19] [20], and the public datasets used to evaluate detectors differ in sensor, placement, sampling rate and protocol [21]. Santoyo-Ramón et al. compared one-class classifiers trained on daily-activity data alone across nine public wearable datasets [22].

Federated learning has recently been applied to fall detection and activity recognition. Rao et al. propose an ensembled, penalised federated framework for detecting falling people [14]. Vu and Nguyen personalise a federated model for anomaly detection in home health monitoring [15]. Gibaut et al. combine centralised and federated training of a transformer for human context recognition [16]. The present study evaluates federated averaging, FedProx and SCAFFOLD on several datasets under one protocol and reports ranking accuracy, threshold transfer, false-positive burden and communication cost together.

Statistical heterogeneity between clients degrades federated averaging, and an experimental study of non-IID partitions found no algorithm that is best in every case [23]. FedProx adds a proximal term that keeps local models close to the global one [17], and SCAFFOLD corrects local gradients with control variates to counter client drift [18]. Personalised federated learning adapts the shared model to each client [24], as in the home-health detector of [15]. Deep networks are often poorly calibrated [25], and Luo et al. traced much of the loss under non-IID data to bias in the classifier layer, which post-hoc calibration reduced [26].

Similar AUROC can coexist with different false-positive burdens because AUROC summarises ranking over all thresholds and does not describe performance at the threshold in use [27]. When non-events greatly outnumber events, two models can order fall and non-fall windows about equally well and still spread the scores of the non-fall windows differently, so a threshold set for the same sensitivity admits different numbers of them. Update compression reduces payload size [28], while the number of rounds required remains a separate determinant of total communication, and this study measures both.

Federated updates still carry information about the training data. Secure aggregation hides individual updates from the server [29], and user-level differential privacy adds clipping and noise to federated averaging at a cost in computation [30]. In mobile crowd sensing, federated learning has been combined with encrypted aggregation and a posted-price incentive for participants [31]. The mobile crowd computing literature treats participation and incentives as design constraints [6] [7], and device behaviour has been used to select clients for crowd-powered federated learning [32]. None of these mechanisms is implemented here (Section VII). Where inference should run is a separate question, studied for fall detection in multilayer mobile edge computing [33] and through edge and cloud latencies [34] [35]; here, on-device scoring is taken as given.

## IV. METHOD

*A. Data.* We use four open datasets (Table I): UniMiB SHAR [10], UMAFall [11], FallAllD [12] and KFall [13]. UMAFall contributes the phone's accelerometer in the right trouser pocket. FallAllD was resampled from 238 Hz to 50 Hz. Its three devices are treated as three separate sets, with D1 as the primary one; the distribution does not state which device index corresponds to the waist, wrist or neck, so no result is interpreted by body position. KFall contains recordings from a waist-worn inertial sensor; the dataset was obtained through the owners’ registration procedure.

All signals are converted to g. Signals recorded above 50 Hz are smoothed with a centred moving average of round(f/50) samples, where f is the sampling rate (estimated per file from the timestamps for UMAFall), zero-padded at the ends of a trial, and linearly interpolated to a 50 Hz grid; UniMiB is distributed at 50 Hz and is not resampled. Signals are clipped at ±8 g, and the sensor axes are used as recorded, without orientation alignment. Gravity is retained in all four sets: the 5% of non-fall windows with the lowest variability of magnitude have a median window-mean magnitude of 0.98 to 1.02 g.

TABLE I. DATASETS AFTER WINDOWING (N AUC: USERS EVALUABLE FOR PER-USER AUROC; N FP: USERS WITH AT LEAST 10 ACTIVITY WINDOWS, USED FOR FALSE-POSITIVE RATES)

| Dataset | Subj. | Windows | Fall | Non-fall | n AUC | n FP |
| --- | --- | --- | --- | --- | --- | --- |
| UniMiB SHAR | 30 | 11,771 | 4,192 | 7,579 | 30 | 30 |
| UMAFall | 19 | 1,988 | 208 | 1,780 | 12 | 18 |
| FallAllD D1 | 14 | 5,967 | 733 | 5,234 | 12 | 14 |
| FallAllD D2 | 13 | 8,160 | 523 | 7,637 | 9 | 13 |
| FallAllD D3 | 14 | 7,288 | 466 | 6,822 | 10 | 13 |
| KFall | 32 | 6,785 | 2,312 | 4,473 | 32 | 32 |

*B. Triggering and windows.* A device scores a 3-s window (150 samples) only when the acceleration magnitude reaches 1.5 g. Triggering on the resultant acceleration is the usual first stage of wearable fall detectors [19] [20]; 1.5 g is the level at which UniMiB's windows were cut, and 3 s is their window length [10], so the setting aligns the nominal trigger level and window duration across datasets. A 1-s refractory period limits repeated triggering around closely spaced peaks; the resulting 3-s windows may overlap. The analysed fall recordings number 4,192 UniMiB samples as distributed, and 208, 1,722 and 2,312 recordings for UMAFall, FallAllD and KFall. Each fall recording yields one window centred on its largest peak, and all fall windows exceeded the 1.5 g trigger threshold, so Table I counts every fall window. An activity trial contributes one window per peak of at least 1.5 g; UniMiB’s windows are used as released. Its authors removed about 4,000 of about 6,000 running windows to balance the release [10], so its 7,579 activity windows are a subsample of the trigger candidates in the recordings; seven of them peak below 1.5 g and are kept. The KFall archive used here contains 2,312 fall recordings, whereas the dataset article reports 2,346 fall motions [13]; the analysed-file manifest is provided in the code repository. A user is evaluable for AUROC when every arm yields an AUROC, which needs at least 3 fall windows and 10 scored activity windows, and for false-positive rates when the user has at least 10 activity windows and, except at UniMiB, recorded activity time; Table I gives both counts. A centred window requires 1.5 s of post-peak data; end-to-end alarm latency was not evaluated.

*C. Model.* The network has three convolutional layers (24, 48 and 48 channels; kernels 7, 5 and 3; stride 2; padding 3, 2 and 1; group normalisation [36] with four groups; ReLU), mean and max pooling, and a linear output. The input has four channels (x, y, z and magnitude). The model has 13,898 parameters, or 55,592 bytes at 32-bit precision.

*D. Training arms.* In the federated arm (FED), each subject is a client. A round is one local epoch per client (Adam [37], learning rate 3e-3, batch size 64, class-weighted cross-entropy, jitter and scale augmentation), followed by averaging [4]. Every client takes part in every round, starts each round with a new Adam state, and is weighted in the average by its number of windows. The class weight is the ratio of non-fall to fall windows over all training subjects, clipped to between 1 and 10 to limit the weight on the rarer class, and CEN uses the same weight. Augmentation scales a window by a factor drawn from 0.92 to 1.08 and adds Gaussian noise of 0.01 g. The centralised arm (CEN) trains the same model on pooled data for as many epochs as the federated arm has rounds. The local-only arm (LOC) takes the flattened four-channel window (600 values in g) as its feature vector. All recordings of a user, falls included, are split at random into two halves by recording and without using the label, so that overlapping windows of one recording stay together. A window in one half is scored against the activity windows of the other half: the score is the mean Euclidean distance to its three nearest windows there, centred by the median and scaled by 1.4826 times the median absolute deviation of the leave-one-out distances within that half (with a floor of 5% of the median). A window is left unscored when the other half has fewer than four activity windows. FED−CEN weights are trained exclusively on training subjects; validation subjects provide labels only for threshold selection. FED−CEN compares the specified federated and centralised training procedures using the same architecture and subject split. FED−LOC compares a supervised cross-user model with a user-specific detector built from non-fall windows only. A fourth arm (FEDALL) adds the subjects of other datasets as extra clients, and Section IV-H lists the pools. For a FallAllD target, the pool excludes every FallAllD device; for other targets, D1 is the only FallAllD set in it. Target validation and test subjects contribute no data to weight training in the cross-user neural-network arms. User-specific models use the cross-fitted reference recordings described above.

*E. Evaluation.* Folds are five-fold and leave-subjects-out, fixed across arms and seeds. For test fold i, the subjects of fold (i + 1) mod 5 form a validation set that is excluded from training, so target-trained cross-user models use three folds for weight training. We report the per-user AUROC averaged over evaluable users and over five seeds. Confidence intervals were obtained from 2,000 user-bootstrap resamples. Unless stated otherwise, intervals are 95% confidence intervals. Each arm’s threshold is the score that 90% of the validation subjects’ fall windows reach, and it is applied unchanged to the test subjects. The 90% target is a design choice that trades missed falls against false-positive windows, and Section V-I repeats the comparison at targets of 80% and 95%. We report the sensitivity it achieves on the test falls, which refers to trigger candidates and not to end-to-end detection, and the false-positive windows per hour it produces. For POOL, the weights use no target data, but the threshold uses the validation subjects of the target dataset. As a retrospective analysis, we also set each arm’s threshold on the pooled held-out falls of the test subjects, which gives 90% sensitivity by construction and uses test labels. The false-positive rate of a user is the number of that user’s activity windows above the threshold divided by the duration of that user’s recorded scripted activity, without summing the durations of overlapping windows, averaged over evaluable users. Total recorded activity time is 2.2 h (UMAFall), 8.7, 11.1 and 7.4 h (FallAllD D1 to D3) and 6.2 h (KFall). UniMiB is distributed as overlapping extracted windows without a time base, so for UniMiB we report the percentage of a user’s activity windows above the threshold. Seeds are averaged within users before the bootstrap; the folds are the same in every seed, thresholds are fixed before resampling, and users are resampled jointly across arms so the intervals do not include variability from retraining.

*F. Hypotheses and objective.* The analysis specified two hypotheses and one estimation objective before the runs. H1: the federated AUROC is at most 0.02 below the centralised one, with the lower bound of the bootstrap interval for the mean per-user difference above −0.02. H2: the federated AUROC exceeds the local-only one by at least 0.05 on the point estimate. Objective 3 is to estimate the effect of adding clients from other datasets (FEDALL−FED), with an exploratory two-sided Wilcoxon signed-rank test [38] against zero and no expected direction. The 60-round setting was added after the 15-round results were seen, and KFall was added after the other datasets were complete and was tested with the same hypotheses. FedProx, SCAFFOLD and the three further local detectors were added after the main results (Section IV-I).

*G. Statistical tests.* The interval for the mean difference is the primary analysis of H1, and the tests on per-user AUROC averaged over seeds are exploratory. As a secondary check, FED−CEN was tested for non-inferiority against the 0.02 margin with a one-sided Wilcoxon signed-rank test applied to the paired differences shifted by the margin. FED−LOC was tested with a one-sided and FEDALL−FED with a two-sided Wilcoxon signed-rank test. The 18 p-values were adjusted together with the Holm procedure [39]. To pool across datasets, we used a DerSimonian–Laird random-effects model [40] with Hartung–Knapp intervals [41], taking each dataset’s variance from the user bootstrap. The three FallAllD sets may include the same volunteers, so we combined them by averaging each user’s differences across devices, resulting in four datasets with 30, 12, 13, and 32 users. Wilcoxon tests used SciPy 1.18.1 with automatic method selection and zero differences excluded. Zero differences occurred only in FEDALL−FED (2 of 30 users at UniMiB, 4 of 12 at UMAFall); the normal approximation was used for the two UniMiB tests (FED−CEN and FEDALL−FED) and the exact distribution for the others. Intervals for false-positive rates come from the same bootstrap over users, using users with at least 10 activity windows. Comparisons that involve the additional arms are exploratory and are reported as bootstrap intervals of the mean paired difference per user, without p-values.

*H. Rounds sweep and pool-only arm.* On UniMiB, UMAFall, FallAllD D1 and KFall, we trained FED and CEN to 120 rounds or epochs and scored the model after 5, 15, 30, 60 and 120 rounds, with the folds, seeds and threshold rule of Section IV-E. A pool-only arm (POOL) trains federated averaging on the other source datasets alone (UniMiB: UMAFall and D1, 33 clients, 7,955 windows; UMAFall: UniMiB and D1, 44 clients, 17,738 windows; FallAllD: UniMiB and UMAFall, 49 clients, 13,759 windows; KFall: UniMiB, UMAFall and D1, 63 clients, 19,726 windows) and scores the target dataset, which contributes no data to weight training. One POOL model is trained per dataset and seed.

*I. Heterogeneity-aware algorithms and further local detectors.* FedProx [17] adds $(\mu/2)\|w - w_g\|^2$ to each client's loss, with $\mu = 0.1$ chosen from 0.01, 0.1 and 1 by validation AUROC at 60 rounds on UMAFall and FallAllD D1. SCAFFOLD [18] (option I) sets each client's control variate $c_i$ to its gradient at the global model, and the server variate $c$ is the window-weighted mean of the client variates. The local gradient $g$ is replaced by $g - c_i + c$ before the Adam update, where $c_i$ and $c$ are from the previous round, following the FED optimiser configuration. Both methods otherwise follow FED and are scored at 15 and 60 rounds. Three further user-specific detectors use the cross-fitted halves and LOC normalisation. Inputs are standardised per feature on the activity windows of the other half. A one-class SVM (RBF kernel with $\gamma = 1/(d \cdot \mathrm{Var})$, where $d$ is the input dimension, and Var is the variance of the standardised reference inputs used to fit the SVM; $\nu = 0.1$) and a dense autoencoder (600–64–16–64–600, ReLU, 200 full-batch Adam steps at learning rate $10^{-3}$ with weight decay $10^{-4}$, log mean squared reconstruction error as the score) are fitted to those windows. A supervised CNN (SUP) with the architecture of Section IV-C is trained for 40 epochs on the activity windows and falls of the other half. SUP uses the evaluated user's own labelled falls, which FED and CEN never see. These arms were run on three seeds, trained separately from the main arms and added after the main results, so their comparisons are exploratory; the comparison uses separately fitted FED and CEN baselines and a common evaluable-user population, for which every arm yields an AUROC (11 of 12 users at UMAFall).

*J. Heterogeneity measures.* Client heterogeneity is summarised by the coefficient of variation of windows per client and the standard deviation of the per-client fall fraction. Device-domain separability is the five-fold cross-validated AUROC of a gradient-boosted classifier that separates the activity windows of one set from those of the other sets (other FallAllD devices excluded for FallAllD targets). Its features include the mean, standard deviation, maximum, and minimum for each channel, and the subsamples are balanced, with up to 4,000 windows per side.

## V. RESULTS

*A. Performance after 60 rounds.* Table II shows the 60-round results. H1 holds in all six dataset/device evaluations. The largest federated deficits are 0.0063 AUROC (FallAllD D3, interval −0.0112 to −0.0023) and 0.0056 (UMAFall, −0.0104 to −0.0017). H2 holds on the point estimate everywhere, with gains from 0.067 (D3) to 0.308 (UMAFall).

TABLE II. 60 ROUNDS, FIVE SEEDS, MEAN PER-USER AUROC OVER THE USERS OF TABLE I (D1 TO D3: FALLALLD DEVICES)

| Set | FED | CEN | LOC | FED−CEN [95% CI] | FED−LOC [95% CI] |
|---|---|---|---|---|---|
| UniMiB | .9955 | .9968 | .8794 | −.0012 [−.0025, −.0003] | +.116 [.091, .142] |
| UMAFall | .9911 | .9968 | .6829 | −.0056 [−.0104, −.0017] | +.308 [.220, .401] |
| FallAllD D1 | .9795 | .9824 | .8937 | −.0030 [−.0065, −.0005] | +.086 [.053, .122] |
| FallAllD D2 | .9830 | .9836 | .8963 | −.0006 [−.0051, +.0032] | +.087 [.052, .120] |
| FallAllD D3 | .9786 | .9849 | .9115 | −.0063 [−.0112, −.0023] | +.067 [.046, .092] |
| KFall | .9888 | .9892 | .7896 | −.0004 [−.0018, +.0009] | +.199 [.185, .213] |

*B. Rounds and false-positive windows.* Similar AUROC values can coexist with different false-positive burdens at the operating point. At 15 rounds, with thresholds fixed on validation subjects, the federated model flags 2.48% of a UniMiB user’s activity window against 0.57% for the centralised model. It produces 70.1 false-positive windows per recorded hour at UMAFall against 3.5, and 48.6 against 20.0 at KFall (Table III), although the AUROC deficits are only 0.0186 at UMAFall (interval −0.0322 to −0.0074) and 0.0143 at KFall (−0.0168 to −0.0119). By 60 rounds, the gap had narrowed in every set except D1, and it remained widest at UMAFall, 20.0 against 3.7 windows per hour. The achieved sensitivity of the frozen thresholds at 60 rounds is 0.84 to 0.90 for FED and CEN, so the differences in false-positive windows occurred at broadly similar achieved sensitivities. A retrospective threshold, which gives 90% sensitivity by construction, also produces more false-positive windows for FED than for CEN in all six sets, which indicates that validation-to-test threshold transfer does not fully explain the gap.

TABLE III. FALSE-POSITIVE WINDOWS FOR FED / CEN PER RECORDED HOUR (UNIMIB: PERCENT OF ACTIVITY WINDOWS) AT VALIDATION-FROZEN THRESHOLDS, ACHIEVED SENSITIVITY AND COST PER PARTICIPANT

| Set | 15 rounds | 60 rounds | Sens. at 60 |
|---|---|---|---|
| UniMiB (% windows) | 2.48 / 0.57 | 0.79 / 0.57 | 0.89 / 0.89 |
| UMAFall | 70.1 / 3.5 | 20.0 / 3.7 | 0.85 / 0.85 |
| FallAllD D1 | 21.7 / 17.4 | 24.4 / 16.9 | 0.89 / 0.89 |
| FallAllD D2 | 24.2 / 18.4 | 20.8 / 19.0 | 0.89 / 0.90 |
| FallAllD D3 | 25.7 / 15.7 | 20.7 / 13.9 | 0.85 / 0.84 |
| KFall | 48.6 / 20.0 | 20.6 / 18.0 | 0.89 / 0.89 |
| Payload, MB (up + down) | 1.67 | 6.67 | |

*C. Heterogeneity of the evaluated sets.* Client size is most uneven at UMAFall (coefficient of variation 1.02, 14 to 530 windows) and most even at KFall (0.08), and the fall fraction varies most between clients at D3 (SD 0.25) and least at KFall (0.03; Table IV). Activity windows alone separate every set from the others with an AUROC of at least 0.99, so the sets differ in input distribution. The FED to CEN ratio of false-positive windows at 15 rounds does not follow the client measures (rank correlation 0.09 with the size CV, $n = 6$): it is highest at UMAFall (20) and UniMiB (4.4) and lowest at D1 (1.2). Adding clients from other datasets (Section V-D) helped at UMAFall and hurt at D1 and KFall. High domain separability coexisted with both positive and negative transfer in these evaluations. False-positive windows are concentrated in a few users. Ranked by false-positive windows under FED at 60 rounds, the top quartile of users holds 47% (KFall) to 96% (UniMiB) of them, while holding 25% to 50% of the activity windows.

TABLE IV. CLIENT AND DATASET HETEROGENEITY (CV: COEFFICIENT OF VARIATION; SD: STANDARD DEVIATION; DOMAIN AUROC: SEPARABILITY FROM THE OTHER SETS)

| Set | Clients | CV of windows | SD of fall fraction | Domain AUROC | FED/CEN FP, 15 r. | FEDALL −FED AUROC |
|---|---|---|---|---|---|---|
| UniMiB | 30 | 0.22 | 0.06 | .9980 | 4.4 | +0.0014 |
| UMAFall | 19 | 1.02 | 0.11 | .9909 | 20.0 | +0.0068 |
| FallAllD D1 | 14 | 0.45 | 0.16 | .9996 | 1.2 | −0.0078 |
| FallAllD D2 | 13 | 0.30 | 0.06 | .9977 | 1.3 | −0.0005 |
| FallAllD D3 | 14 | 0.48 | 0.25 | .9997 | 1.6 | +0.0037 |
| KFall | 32 | 0.08 | 0.03 | .9997 | 2.4 | −0.0579 |

*D. Cross-site clients.* Adding clients from other datasets did not help consistently (Objective 3). At UMAFall, it raised AUROC by 0.0068 (interval 0.0013 to 0.0133). At UniMiB, D2 and D3, the interval included zero. At D1, it lowered AUROC by 0.0078 (interval −0.0146 to −0.0018), and at KFall by 0.0579 (interval −0.0633 to −0.0527), with false-positive windows rising from 20.6 to 161.8 per hour. Clients are weighted by window count, so at KFall the larger source datasets dominate the average. In a separate three-seed comparison, giving each dataset equal total weight raised the AUROC of FEDALL from 0.9325 to 0.9573 at 60 rounds (difference +0.0248, interval 0.0215 to 0.0282) and lowered false-positive windows from 157.8 to 81.2 per hour. It remained below FED across the same seeds (0.9887; difference −0.0314; interval −0.0355 to −0.0273), and its false-positive burden remained above the main five-seed FED estimate of 20.6 windows per hour. Weight dominance therefore partially explains the KFall loss.

*E. Communication.* Each participant uploads 55,592 bytes and downloads 55,592 bytes in each round, which is 1.67 MB over 15 rounds and 6.67 MB over 60. Uploading a user’s triggered windows would cost a median of 75 kB (UMAFall), 349 kB (UniMiB) or 384 kB (FallAllD D1), at 900 bytes per window. Model updates are counted as 32-bit floats and a raw window as 150 samples of three axes at 16 bits, excluding the magnitude channel and protocol overhead. Under the evaluated data volumes and precision assumptions, federated training required more communication than uploading the extracted windows. One scoring pass costs about 0.40 million multiply-accumulates and runs only when the trigger fires. SCAFFOLD additionally exchanges a model-sized control variate in each direction, which doubles the per-round payload (13.3 MB over 60 rounds), and update compression [28] was not applied. Operation counts and payload sizes are analytical estimates; device latency, energy use and lifecycle carbon [9] were not assessed.

*F. Tests and pooling.* After Holm adjustment, all six FED−CEN differences are non-inferior at the 0.02 margin (adjusted $p \leq 0.016$), and FED exceeds LOC in all six dataset/device evaluations (adjusted $p \leq 0.016$). The random-effects estimate of FED−CEN over the four datasets is −0.0019 (95% CI −0.0049 to +0.0011, $I^2 = 67\%$). The pooled gain over LOC is 0.167 (95% CI 0.016 to 0.317), with substantial between-dataset heterogeneity ($I^2 = 97\%$). For FEDALL−FED, only the KFall loss survives adjustment (adjusted $p < 10^{-8}$); the UMAFall gain and the D1 loss do not (adjusted $p = 0.20$ and 0.21). The pooled difference is −0.013 (95% CI −0.061 to +0.035, $I^2 = 99\%$), so across datasets the direction is undetermined. At 60 rounds, FED produces more false-positive windows than CEN at UMAFall (+16.2 per hour, 95% CI 5.9 to 29.7), D1 (+7.5, 1.0 to 18.8) and D3 (+6.8, 3.3 to 10.7); at the other three sets, including UniMiB (+0.22 percentage points, −0.02 to 0.58), the interval includes zero.

*G. Rounds sweep and pool-only arm.* Fig. 1 and Table V show the sweep. CEN varied little across the five checkpoints: its AUROC changed by at most 0.0043 (D1), and from 15 epochs on, its false-positive rate varied by at most 2.7 windows per hour (KFall) and 0.01 percentage points (UniMiB). The federated model behaved differently in the two measures. By 30 rounds, its AUROC was within 0.008 of the 120-round value, whereas its false-positive burden generally decreased up to 120 rounds, though not at every set. From 60 to 120 rounds, the AUROC of FED increased by at most 0.0033 (UMAFall), while its false-positive rate at UniMiB and UMAFall fell by a fifth to two-fifths, and the cost per participant doubled to 13.3 MB. At 120 rounds, FED and CEN were within 1.7 windows per hour at D1 and KFall, but FED remained above CEN at UniMiB (0.64% against 0.56%) and UMAFall (11.6 against 3.9), where the AUROC differences were only 0.0006 and 0.0024. The achieved sensitivity of both models varied by at most 0.02 within a set across checkpoints, so the reduction in false-positive windows occurred with only small changes in achieved sensitivity.

The pool-only arm measures transfer from the source datasets to a dataset whose training subjects it never uses. At UMAFall it reaches AUROC 0.9970 at 60 rounds (95% CI 0.9939 to 0.9996), similar to CEN (0.9968) and above FED (0.9911), but its validation-selected threshold produces 11.1 false-positive windows per hour against 3.7 for CEN at similar sensitivity (0.86 and 0.85). Elsewhere, transfer is poor: AUROC is 0.9552 at UniMiB, 0.9241 at D1 and 0.8730 at KFall, with 12% of UniMiB activity windows and 100 and 370 windows per hour at D1 and KFall above the threshold. The contrast with FED mixes training-set size, number of clients and dataset mix (Section IV-H lists the pools).

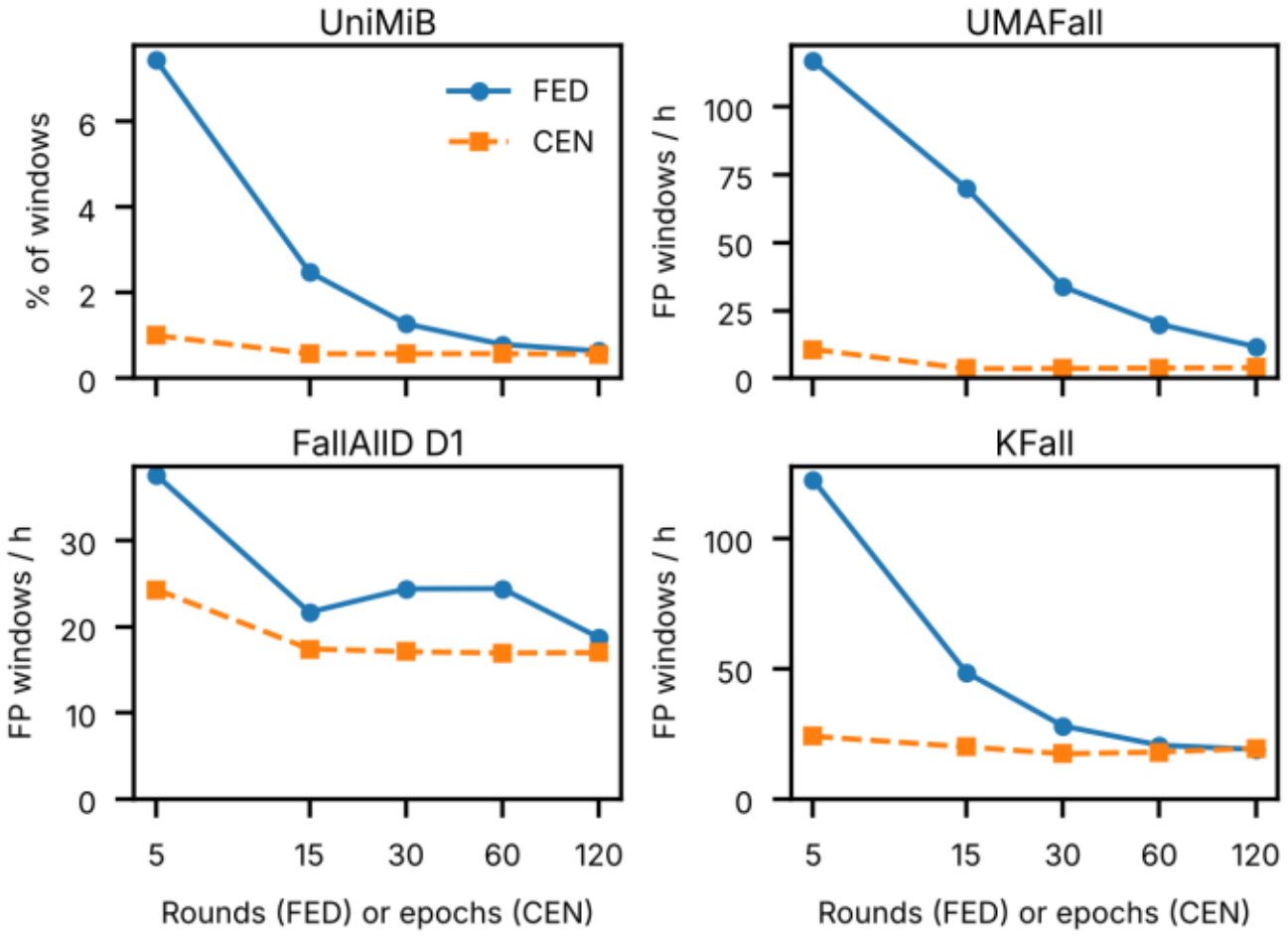

Fig. 1. False-positive windows per recorded hour (UniMiB: percent of activity windows) with validation-frozen thresholds against rounds (solid, FED) and epochs (dashed, CEN). One participant exchanges 0.111 MB per round.

TABLE V. ROUNDS SWEEP, FED AND CEN: AUROC / FALSE-POSITIVE WINDOWS PER HOUR (UNIMIB: PERCENT OF WINDOWS)

| Set/arm | 5 | 15 | 30 | 60 | 120 |
| --- | --- | --- | --- | --- | --- |
| UniMiB FED | .9641/7.43 | .9880/2.48 | .9943/1.27 | .9955/0.79 | .9962/0.64 |
| UniMiB CEN | .9949/1.00 | .9967/0.57 | .9968/0.57 | .9968/0.57 | .9968/0.56 |
| UMAFall FED | .9347/117 | .9780/70.1 | .9868/33.8 | .9911/20.0 | .9944/11.6 |
| UMAFall CEN | .9950/10.7 | .9966/3.5 | .9967/3.6 | .9968/3.7 | .9968/3.9 |
| FallAllD D1 FED | .9621/37.6 | .9775/21.7 | .9807/24.4 | .9795/24.4 | .9792/18.7 |
| FallAllD D1 CEN | .9786/24.3 | .9817/17.4 | .9829/17.1 | .9824/16.9 | .9819/17.0 |
| KFall FED | .9452/123 | .9752/48.6 | .9843/28.0 | .9888/20.6 | .9899/19.0 |
| KFall CEN | .9872/24.1 | .9895/20.0 | .9896/17.3 | .9892/18.0 | .9888/19.5 |

*H. Heterogeneity-aware algorithms and user-specific detectors.* Table VI gives the 60-round results. FedProx changed the AUROC of FED by at most 0.0039 and had no consistent effect on the false-positive burden: at 60 rounds it fell at UMAFall (21.3 to 13.5 windows per hour) and rose at D3 (14.4 to 23.7), and elsewhere the intervals included zero. SCAFFOLD’s largest reported improvement occurred at UMAFall, where it raised the 15-round AUROC by 0.0151 (95% CI 0.0055 to 0.0268) and reduced false-positive windows at 60 rounds to 3.8 per hour, close to the CEN point estimate of 4.3, although its achieved sensitivity was lower (0.80 against 0.86). Elsewhere, its effects were small, apart from more flagged UniMiB windows at 15 rounds (2.2 percentage points, interval 0.7 to 4.1), and neither method removed the FED to CEN gap at D2 or KFall. The three detectors fitted to non-fall windows alone scored AUROC 0.69 to 0.95 and flagged 13% to 60% of the activity windows. FED exceeded each in all 18 comparisons, by at least 0.05 in 16. SUP had the highest AUROC among the evaluated local detectors. FED exceeded it by 0.0267 at UniMiB, 0.0402 at UMAFall, and 0.0208 at KFall, whereas at D1, D2, and D3 it fell short by 0.0014, 0.0108, and 0.0042, with an interval excluding zero only at D2.

TABLE VI. THREE-SEED COMPARISON OF FEDERATED, CENTRALISED AND USER-SPECIFIC METHODS: AUROC AND FALSE-POSITIVE WINDOWS PER HOUR (UNIMIB: PERCENT OF WINDOWS)

| Set | FED | PROX | SCAF | CEN | SUP | k-NN | OCSVM | AE |
| --- | --- | --- | --- | --- | --- | --- | --- | --- |
| *AUROC* | | | | | | | | |
| UniMiB | .9954 | .9956 | .9961 | .9969 | .9687 | .8792 | .7922 | .8568 |
| UMAFall | .9873 | .9912 | .9932 | .9968 | .9471 | .7228 | .6925 | .7376 |
| D1 | .9814 | .9825 | .9820 | .9831 | .9828 | .8932 | .9218 | .9134 |
| D2 | .9820 | .9808 | .9819 | .9826 | .9928 | .8910 | .8443 | .8880 |
| D3 | .9809 | .9786 | .9856 | .9845 | .9851 | .9225 | .9495 | .9448 |
| KFall | .9886 | .9883 | .9891 | .9894 | .9678 | .7964 | .8143 | .8167 |
| *False-positive windows per hour (UniMiB: % of windows)* | | | | | | | | |
| UniMiB | 0.81 | 0.78 | 0.76 | 0.50 | 7.26 | 36.9 | 50.1 | 41.4 |
| UMAFall | 21.3 | 13.5 | 3.76 | 4.28 | 79.4 | 348.4 | 445.4 | 445.6 |
| D1 | 18.9 | 18.7 | 18.6 | 16.6 | 14.8 | 134.4 | 102.0 | 118.6 |
| D2 | 21.1 | 26.7 | 26.4 | 16.9 | 9.08 | 157.2 | 225.2 | 164.0 |
| D3 | 14.4 | 23.7 | 16.0 | 14.3 | 16.2 | 153.5 | 119.2 | 129.4 |
| KFall | 20.9 | 21.0 | 20.8 | 16.8 | 42.4 | 334.7 | 307.0 | 316.3 |

Note: FED, PROX, SCAF and CEN are evaluated after 60 rounds or epochs; the user-specific training procedures are given in Section IV-I; D1 to D3 are FallAllD sets. PROX, FedProx; SCAF, SCAFFOLD; SUP, supervised user-specific CNN (40 epochs, unlike the other neural arms); K-NN, nearest-neighbour detector (LOC); OCSVM, one-class SVM; AE, autoencoder.

*I. Sensitivity to the trigger level and the sensitivity target.* The trigger level and the sensitivity target were varied after training, with thresholds frozen on the validation subjects as before. Across trigger levels of 1.5, 2.0 and 2.5 g and targets of 0.80, 0.90 and 0.95, FED produced more false-positive windows than CEN at 60 rounds in 47 of 54 combinations of set and setting, and the interval excluded zero in 23. The target mattered more than the trigger. At 1.5 g, the interval excluded zero in one of the six sets at a target of 0.80 and in six at 0.95, and the gap grew from 5.5 to 32.0 windows per hour at UMAFall and from 0.6 to 19.5 at D3. This analysis used the three-seed fits of Section IV-I, whose FED sensitivity at 1.5 g and 90% (0.84 to 0.89 across sets) differs slightly from that in Table III. At 2.5 g it fell to 0.71 to 0.85. The direction of the FED to CEN difference therefore held in most settings, whereas its size depended strongly on the target. Table III reports the 1.5 g trigger and 90% validation-sensitivity setting.

## VI. DISCUSSION

*A. Reporting the operating point.* A federated detector with an AUROC close to that of a pooled one can produce many more false-positive windows at the threshold chosen for 90% validation sensitivity, and the two quantities respond differently to training length (Section V-G) and to the sensitivity target (Section V-I). Detectors intended for deployment should therefore be compared at a fixed operating point, with the achieved sensitivity reported next to the false-positive burden.

*B. Sources of the federated gap.* A proximal term did not remove the gap between federated and centralised training, and the client measures of Table IV did not track it. SCAFFOLD improved the UMAFall AUROC at 15 rounds. At 60 rounds, its false-positive-window rate approached the CEN estimate, but its achieved sensitivity was lower (0.80 against 0.86), so these results do not establish equivalent operating-point performance. The evaluated correction did not consistently eliminate the operating-point gap at the other sets, and it doubles the payload. More rounds narrowed the gap at most sets (Section V-G). Methods intended to address heterogeneity should therefore be evaluated with operating-point measures as well as AUROC.

*C. Combining datasets and user-specific models.* Combining the evaluated datasets did not consistently improve performance: adding clients helped at one set, hurt at two and had intervals including zero at three, and only the KFall loss survived Holm adjustment (Section V-F). A supervised model fitted to the user’s own falls matched or exceeded the federated model at the three FallAllD sets, where the main cross-user models had their lowest AUROC values (Table II), and trailed it at the other three. Cross-user federated training does not require labelled falls from the evaluated user, unlike SUP.

*D. Per-user calibration.* Because false-positive windows concentrate in a few users (Section V-C), we calibrated the score s of each window, the difference of the two output logits, at 15 rounds. The calibrated score was $s_{\mathrm{cal}} = (s - m)/\max(1.4826 \cdot \mathrm{MAD}, 0.2)$, where m and MAD are the median and the median absolute deviation of that user’s activity-window scores in the other cross-fitted half of the user’s recordings (users with fewer than 5 such windows used the values of the training subjects). Calibration used separate five-seed model fits, and raw and calibrated scores were evaluated from the same fitted models. One shared threshold was then fixed on the calibrated validation falls. At 15 rounds across five seeds, calibration did not reduce false-positive windows at the 90% target. False-positive windows per hour rose from 69.3 to 80.4 at UMAFall and from 23.2 to 43.1 at D1, and the percentage of UniMiB activity windows flagged rose from 2.47 to 11.87. Achieved sensitivity fell to 0.57 at UMAFall and 0.73 at D1, and AUROC fell by 0.005 to 0.026.

## VII. LIMITATIONS AND FUTURE WORK

The falls are scripted and were performed mostly by young adults, so false-positive counts are not rates of daily life. Only 9 to 12 users are evaluable for AUROC in the UMAFall and FallAllD sets, which limits power; the tests and pooled estimates are exploratory. The thresholds rest on 2 to 7 validation subjects per fold, so the achieved sensitivity deviates from the 90% target (0.84 to 0.90 for FED and CEN at 60 rounds). Target-trained cross-user models use three of the five subject folds for weight training, and the 60-round setting was chosen after the 15-round results. Every client has labelled falls, whereas in practice falls are rare; labels based on confirmed events or caregiver annotations would test that assumption. The updates carry no differential privacy or secure aggregation, and no participation or incentive mechanism is modelled; adding them would measure their cost in accuracy and false-positive windows. Window length, the refractory period and the class-weight clip were not varied, and falls with impacts weaker than the 1.5 g trigger were not examined. The additional arms rest on three seeds and were fitted separately from the main arms; in those fits, the FED to CEN difference at D1 and D3 was not reproduced at the 1.5 g and 90% setting, so the gaps there are uncertain. Future work could use continuous recordings from older adults to assess event-level detection, duplicate suppression and alarm latency under realistic privacy and participation constraints. Client-level adaptation, calibration of the score distribution during training and source-dataset weighting are options for narrowing the false-positive gap. Behaviour-based selection of participants [32] would replace the assumption that every client takes part in every round, and measured energy use would allow lifecycle accounting [9].

## VIII. CONCLUSION

Federated training can keep acceleration recordings on the device and rank falls almost as well as pooled training, but the false-positive-window burden at a validation-selected threshold is a separate outcome that should accompany AUROC. That burden varied across datasets, training durations and aggregation methods, and no remedy tested here removed it in every setting. Combining the evaluated datasets yielded no consistent gains, and a model trained on other people’s recordings can approach the performance of a detector fitted to an individual’s own labelled falls, which is relevant to users with few or no recorded falls. Because the falls were scripted and analysed retrospectively, these conclusions inform deployment design and not the false-positive rate in daily life.

## DATA AVAILABILITY

The datasets used in this study are available from the following sources:

UniMiB SHAR: http://www.sal.disco.unimib.it/technologies/unimib-shar/

UMAFall: https://figshare.com/articles/dataset/UMA_ADL_FALL_Dataset_zip/4214283

FallAllD: https://ieee-dataport.org/open-access/fallalld-comprehensive-dataset-human-falls-and-activities-daily-living

KFall: https://sites.google.com/view/kfalldataset

## CODE AVAILABILITY

The code to reproduce all experiments is available at https://github.com/Dr-PKDP/FMCL-Fall-Detection.